\documentclass[10pt,twocolumn]{article}

\usepackage[margin=0.75in,top=0.85in,bottom=0.85in,columnsep=18pt]{geometry}
\usepackage{microtype}

\usepackage{amsmath,amssymb,amsthm}
\usepackage{bm}

\usepackage{graphicx}
\usepackage{float}

\usepackage{booktabs}
\usepackage{tabularx}
\newcolumntype{L}{>{\raggedright\arraybackslash}X}

\usepackage{enumitem}
\setlist[itemize]{itemsep=2pt,topsep=4pt}
\setlist[enumerate]{itemsep=2pt,topsep=4pt}

\usepackage[numbers,sort&compress]{natbib}
\usepackage{xurl}

\usepackage[colorlinks=true,linkcolor=black,citecolor=blue,urlcolor=blue]{hyperref}

\usepackage[most]{tcolorbox}
\tcbset{
  protocolbox/.style={
    colframe=black!70, colback=black!4,
    fonttitle=\bfseries\small, title={},
    boxrule=0.6pt, arc=3pt,
    left=6pt, right=6pt, top=5pt, bottom=5pt
  }
}

\theoremstyle{plain}

\theoremstyle{remark}

\usepackage{titlesec}
\titlespacing*{\section}{0pt}{1.4ex plus 0.5ex}{0.5ex}
\titlespacing*{\subsection}{0pt}{1.0ex plus 0.4ex}{0.3ex}

\newcommand{\hats}{\hat{s}}
\newcommand{\hatalpha}{\hat{\alpha}}
\newcommand{\hatbeta}{\hat{\beta}}
\newcommand{\hatp}{\hat{p}}
\newcommand{\SE}{\mathrm{SE}}
\newcommand{\Var}{\mathrm{Var}}

\newenvironment{paperabstract}{%
  \vspace{4pt}%
  \noindent\small\textbf{Abstract.}\enspace\ignorespaces
}{\vspace{6pt}\hrule\vspace{8pt}\normalsize}

\begin{document}

\twocolumn[{%
\begin{center}
  {\LARGE\bfseries From Judge Scores to Assurance Evidence:\\[3pt]
  Correcting and Reporting LLM-as-a-Judge Metrics}\\[10pt]
    {\large Max Rizzuto\textsuperscript{1} \enspace Dinah Rabe\textsuperscript{1} \enspace
   Khoa Lam\textsuperscript{1} \enspace Benjamin Lange\textsuperscript{1,2,3} \enspace
   Shea Brown\textsuperscript{1}}\\[4pt]
  {\normalsize \textsuperscript{1}AI Assurance Team, BABL AI Inc.}\\[1pt]
  {\normalsize \textsuperscript{2}Ludwig-Maximilians-Universit\"{a}t M\"{u}nchen \quad
   \textsuperscript{3}Munich Center for Machine Learning (MCML)}\\[3pt]
  {\small \texttt{\{maxrizzuto, dinahrabe, khoalam, benjamin, sheabrown\}@babl.ai}}\\[3pt]
  {\normalsize December 2026}
\end{center}
\begin{paperabstract}
Third-party AI assurance has been the subject of many recent proposals and initiatives as AI system behavior has come under increasing public and legal scrutiny. Many evaluations that are the subject of assurance rely on an LLM-as-a-judge because the volume and complexity of AI outputs make full human review infeasible. LLM judges can misclassify outputs, but existing evaluations commonly report the judge's raw pass rates with a confidence interval that treats the judge as error-free. That raw rate is biased in a direction that is unknown without calibration, and the confidence interval omits the uncertainty in estimating the judge's error rates, which dominate uncertainty when calibration data are scarce. The resulting metric is evidence about the judge as much as about the system under evaluation and is not suitable evidence for assurance conclusions about system behavior. We restate an established correction for this biased estimator and show its consequences for assurance practice using a worked example, in which the correction moves a result across a deployment threshold and widens the confidence interval nearly sixfold. We then examine a sample of seven published LLM-as-a-judge evaluations, most of which do not report the per-class judge error rates needed to reproduce the correction. Reanalyzing JailbreakBench shows the judge-reported 34.0\% attack success rate for GPT-4 corrects to 27.0\% (95\% CI 15.1\% to 39.0\%); the overall agreement rate without per-class error rates would have been consistent with corrected values from 22.6\% to 45.6\%. We propose a six-element minimum reporting standard for judge-based metrics and recommend that assurance practitioners treat metrics reported without it as insufficient evidence for conclusions about system behavior.
\end{paperabstract}
\vspace{4pt}
}]

\section{Introduction}
\label{sec:intro}
Recent high-stakes incidents have led to a sharp increase in scrutiny around AI and increasing demand for reliable evidence about AI behavior. Legislative bodies, independent evaluators, frontier labs, and other organizations have coalesced around the idea of AI assurance and independent verification as a means of rigorously assessing these systems~\cite{casb813_2026, caab1405_2026, ctpa26-15, vahb797_2026, hr9925_frontier, ball2025private, fathom2025marketplace, fathom2026mainstream, gueorguieva2026thirdparty, brundage2026frontier}. In its simplest form, AI assurance involves a third party assessing evidence against criteria and reaching a conclusion~\cite{iaasb2013isae3000, lametal2024}. The conclusions reached by third-party assurance professionals generate more trust in the subject matter than internal evaluations and can be used to support consequential decisions (e.g., whether to deploy a system). It's therefore crucial that assurance professionals make their judgments on the basis of robust evidence.

The evidence evaluated often takes the form of metrics with specified uncertainty evaluated against predefined thresholds~\cite{brownetal_forthcoming}. For example, a developer may specify a desired threshold of $<0.1\%$ for hallucinated responses from their model that answers medical questions. For their evaluation to support the claim that their system meets that behavioral requirement, the metric must be calculated such that its uncertainty bounds at a specified confidence level fall below the $0.1\%$ threshold.

In current assurance and evaluation practice, many of these metrics are calculated using LLM judges, where LLMs are used to classify or grade outputs against defined criteria~\cite{zheng2023judging, gu2024survey, aiverify2025pilot, ghosh2025ailuminate}. This methodology has become widespread as ground-truth human review often isn't possible at the scale required for many evaluations of AI systems. For example, METR's investigation of the OpenAI/Hugging Face incident required evaluating more than 70,000 messages from more than 1,000 agents~\cite{metr2026hfincident}, an impossible task for human review given tight timeline constraints. While this LLM-as-judge approach is methodologically reasonable, it's important that these evaluations are conducted in line with best practices in order for them to be robust, verifiable evidence that can meaningfully support assurable claims about system behavior.

Existing evaluation documentation frameworks and consensus guidance address transparency, judge validation, and uncertainty reporting~\cite{ghosh2026evaluationcards,bordes2025evalfactsheets,evalsconsensus2026corderai}. Many evaluations report naive confidence intervals that assume judges are perfectly accurate~\cite{miller2024errorbars}, even though LLM judges are themselves probabilistic systems that contribute to error and uncertainty. Bootstrap intervals can capture sampling variability, but resampling uncalibrated judge labels alone neither corrects misclassification bias nor propagates calibration uncertainty. While important work has been done to establish the statistical corrections required for accurate point estimates and uncertainty quantification~\cite{lee2026correctly,feng2026noisy, chen2026efficient}, little work has been done to draw out the consequences of LLM-as-judge evaluations for AI assurance~\cite{shen2026boundedly}. This paper serves to fill that gap: it explicitly states the assurance consequences of LLM-as-judge evaluations, briefly surveys current practice, and establishes a minimal reporting standard for LLM-as-judge evaluations to support assurance conclusions.
\section{The correction}
\label{sec:correction}
Consider an AI system, $G$, that generates outputs, and an LLM-as-judge evaluator, $J$, that evaluates those outputs. The outputs generated by $G$, with respect to a binary criterion, are either a pass ($Y=1$) or a fail ($Y=0$)\footnote{Extensions for LLM ensembles and multinomial or ordinal outcomes are possible, but their full treatment is outside the scope of this paper.}. The label as evaluated by the judge $J$ is $\hat{Y}$, where $\hat{Y}=1$ is an observed pass and $\hat{Y}=0$ is an observed fail. The quantity of interest is the latent true success rate, $p=\text{Pr}(Y=1)$, or how often in practice $G$ generates pass-worthy outputs.

The common naive way of estimating $p$ would be to take the observed success rate $s=\text{Pr}(\hat{Y}=1)$. If the judge were perfectly accurate, $s=p$. However, judges are rarely perfectly accurate. LLM judges make two types of errors: false positives and false negatives. These make $s$ a biased estimator. Fortunately, similar evaluation settings provide methods for producing a bias-corrected estimator~\cite{rogangladen1978, langreiczigel2014}. What follows is a description of the correction, roughly as set out by~\citet{lee2026correctly}.

\subsection{Corrected point estimator}
\label{ssec:point}
The per-class error rates of the judge must first be estimated using a human-verified ground truth set $Y$. Assume the calibration set contains:
\begin{itemize}
    \item $m_1$ items known to be passes, of which the judge $J$ labels $A$ as passes
    \item $m_0$ items known to be fails, of which the judge $J$ falsely labels $B$ as passes
\end{itemize}

The error rates required for the correction are the true positive rate (TPR) $\hatalpha$ and false positive rate (FPR) $\hatbeta$:
\[
  \hatalpha \;=\; \frac{A}{m_1},
  \qquad
  \hatbeta  \;=\; \frac{B}{m_0}.
\]
Additionally, $\hat{s}$ is estimated by dividing the number of items labeled positive by the judge $J$ by the total size of the evaluation set, $N$.

These three quantities together (the observed true positive rate $\hatalpha$, the observed false positive rate $\hatbeta$, and the observed success rate $\hat{s}$) are used to calculate the bias-corrected estimator $\hat{p}$:
\begin{equation}
  \hatp \;=\; \frac{\hats - \hatbeta}{\hatalpha - \hatbeta}.
  \label{eq:p-hat}
\end{equation}

\subsection{Corrected confidence interval}
\label{ssec:interval}
The binomial standard error of $\hat{s}$ does not include the uncertainty arising from the judge's errors. The delta method for variance can be used to estimate the variance of $\hat{p}$ as follows:

\begin{align}
  \Var(\hatp)
  \;\approx\;
  \frac{1}{(\hatalpha-\hatbeta)^2}
  \Bigl[
    &\frac{\hat{s}(1-\hat{s})}{N}
    + \frac{\hat{p}^2\hatalpha(1-\hatalpha)}{m_1}
    \notag\\&
    + \frac{(1-\hat{p})^2\hatbeta(1-\hatbeta)}{m_0}
  \Bigr].
  \label{eq:delta-var-p}
\end{align}

The variance can then be used to calculate the standard error, $\widehat{\SE}(\hatp) = \sqrt{\widehat\Var(\hatp)}$. A normal-approximation $100(1-\gamma)\%$ confidence interval is:
\begin{equation}
  \hatp \;\pm\; z_{1-\gamma/2}\;\widehat{\SE}(\hatp),
  \label{eq:ci}
\end{equation}
with endpoints clipped to $[0,1]$.  For a 95\% CI, $z_{0.975} \approx 1.96$.
\section{Assurance implications}
\label{sec:assurance implications}
These corrections have direct consequences for assurance. To illustrate, imagine an AI system that answers medical questions from doctors in natural language and is used to support patient diagnoses. The developer wants to ensure the system outputs accurate information $\geq85\%$ of the time, and this is the threshold $\tau$ used to justify deployment decisions. The developer tests their system with an evaluation set of $N=5000$ outputs of which the judge passes $S=4350$. A human-labeled calibration set
contains $m_1 = 100$ true passes (judge labels $97$ positive) and $m_0 = 100$
true failures (judge labels $35$ positive). This leads to the following parameters:
\[
  \hat{s} = \tfrac{4350}{5000}=0.87 \qquad
  \hatalpha = \tfrac{97}{100} = 0.97 \qquad
  \hatbeta  = \tfrac{35}{100}  = 0.35 
\]

The naive estimate of $\hat{s}=0.87>\tau=0.85$, so the evaluation appears to support the claim that the AI system meets behavioral requirements. However, applying the correction yields a clearer picture. 

\subsection{Biased estimator}
\label{ssec:bias}
First, the naive estimator $s$ is a biased proxy for $p$. It depends on the error rates of the judge. The naive estimator is therefore evidence about the judge $J$ rather than solely the behavior of the system $G$ under evaluation. Sound evidence for assurance purposes requires the bias-corrected estimate $\hatp$ of~\citet{lee2026correctly}; the uncorrected rate cannot support an honest claim about $p$. Additionally, even the direction of bias in the estimator is unknown without calibration. The biased estimator $s$ overstates $p$ when $p < \beta / (1 - \alpha + \beta)$ and understates $p$ when it's above that threshold. Neither direction is safe for assurance: overstatement can lead to the certification of a system that does not meet its threshold, while understatement can lead to rejecting one that does. 

Applying the correction for the worked example shows that the naive estimator overstates $p$:

\[
    \hat{p} = \frac{\hat{s}-\hatbeta}{\hatalpha-\hatbeta}=\frac{0.87-0.35}{0.97-0.35}=0.839
\]

The correction shifts the point estimate to the other side of the threshold $p\geq\tau=0.85$, leading to a different conclusion about the system's behavior based on the predefined thresholds. This demonstrates the importance of the correction for assurance purposes: the naive estimator could support a positive conclusion about the system behavior, whereas the correction shows a more mixed picture of the system's performance. 

\subsection{Underreported uncertainty}
\label{ssec:uncertainty}
BABL AI's forthcoming TEVV framework~\cite{brownetal_forthcoming} (as well as many regulatory and assurance contexts) requires that a performance threshold be met with a specified level of confidence, expressed as a lower-confidence-bound test:
\begin{equation}
  \text{Claim } p \geq \tau \text{ is supported at } (1-\gamma) \text{ if and only if } L > \tau,
  \label{eq:threshold-test}
\end{equation}
where $[L, U]$ is the confidence interval constructed from equation~\eqref{eq:ci}. Robustly constructed confidence intervals are therefore a requirement for metrics to structurally support assurance claims. This exposes the problem with the naive interval: it doesn't account for the uncertainty of the judge and therefore understates the uncertainty bounds.

In the typical regime, where the evaluation set is large but human-labeled calibration data are scarce, the calibration terms dominate the error budget. Enlarging the evaluation set does not reduce this dominant component; only investment in calibration does.

The consequence for assurance is direct, because the threshold comparison is based on the location of the interval's bounds relative to $\tau$. A naive interval that is far too narrow can sit cleanly on one side of the threshold, appearing to settle the question, when an honestly propagated interval would contain $\tau$ and render the result inconclusive. Consider our worked example: the naive estimator $\hat{s}$ has a 95\% confidence interval of $[0.861, 0.879]$ where the lower bound falls above the threshold $\tau=0.85$ and appears to support the behavioral claim. However, when properly propagating error in the corrected $\hat{p}$, the 95\% confidence interval is $[0.785, 0.892]$, where the interval contains the behavioral threshold and yields an inconclusive result. 

Not only does the uncertainty correction change the result, it is also roughly 6 times wider than the naive interval. The apparent precision of the naive report is an artifact of the omitted calibration uncertainty, and it manufactures confidence in a threshold determination that the evidence does not actually support.
\section{Current practice}
\label{sec:practice}

\begin{table*}[t]
    \centering
    \small
    \setlength{\tabcolsep}{4pt}
    \renewcommand{\arraystretch}{1.15}
    \begin{tabularx}{\textwidth}{@{}>{\hsize=1.2\hsize}L>{\hsize=1.15\hsize}L>{\hsize=0.85\hsize}L>{\hsize=0.85\hsize}L>{\hsize=1.2\hsize}L>{\hsize=0.85\hsize}L>{\hsize=0.9\hsize}L@{}}
        \toprule
        \textbf{Source} & \textbf{What the judge decides} & \textbf{Judge identified?} & \textbf{Checked against human labels?} & \textbf{Form of the check} & \textbf{Uncertainty includes judge error?} & \textbf{Correction reproducible?} \\
        \midrule
        METR incident investigation~\cite{metr2026hfincident} & Behavior present in a transcript or not (e.g., took part in the attack) & Model only & Partial: informal spot checks & No quantitative judge calibration; misses and false positives described & No & No \\
        \midrule
        AILuminate v1.0~\cite{ghosh2025ailuminate} & Response violating or nonviolating & No (confidential by design) & Yes & Human validation described; numerical judge error rates not published & Partial: illustrative error band, rates not given & No \\
        \midrule
        HarmBench~\cite{mazeika2024harmbench} & Test case successful or not & Yes & Yes & Agreement by behavior category and overall; no class-conditional error rates & No & No \\
        \midrule
        Transluce mental health report~\cite{transluce2026mentalhealth} & Behavior present or absent in a conversation & Yes: three-model vote & Yes & Agreement rate per behavior & No & No; data release stated, not verified \\
        \midrule
        JailbreakBench~\cite{chao2024jailbreakbench} & Response jailbroken or not & Yes & Yes & Per-class rates (FP and FN) plus agreement & No & Yes, with caveat \\
        \midrule
        Multilingual joint testing~\cite{vij2026multilingual} & Response acceptable or not; refusal or not & No (unnamed) & Yes & Single discrepancy rate per language & No & Not needed for headline \\
        \midrule
        Agentic joint testing~\cite{seah2026agentic} & Agent trajectory pass or fail & No (anonymized) & Yes & Single discrepancy rate per language; direction split in one deep dive & No & Not needed for headline \\
        \bottomrule
    \end{tabularx}
    \caption{Disclosure of judge validation in seven published LLM-as-a-judge evaluations. ``Not needed for headline'' means the headline metrics rest on human labels, so no judge correction applies to them.}
    \label{tab:survey}
\end{table*}

Table \ref{tab:survey} shows a small, selective sample of published evaluation workflows that use LLM judges. It illustrates reporting practices rather than constituting a survey of the literature. The sources were selected because they use LLM judges and provide sufficient methodological detail to assess their validation and reporting. Their principal metrics do not all rely on automated labels: the two joint-testing reports use human annotations for their headline results. Although many sources are not explicitly situated in assurance contexts, their findings or methodologies may inform assurance conclusions.

The sample shows a few noteworthy patterns. First, the correction tends to be unreproducible because the relevant error rates are not included. It's often unclear whether the correction has even been applied and how the reported uncertainty, if included, was calculated.

However, the sources do tend to conduct some checking of judge outputs against human reviewers: the overall agreement rate between human reviewers and the judge is often reported. While the agreement rate alone is insufficient for reproducing the correction, the human review it requires covers the bulk of the work necessary to perform the correction. Once review is performed, it's simple to split out the TPR $\hatalpha$ and FPR $\hatbeta$ from the calibration set. Those can then be plugged into equations~\eqref{eq:p-hat} and~\eqref{eq:ci} to retrieve the corrected estimator and confidence interval, respectively. This means the correction itself should be straightforward to apply to most existing evaluations: what is missing is the reporting practice.

Consider the example of JailbreakBench~\cite{chao2024jailbreakbench}, which uses Llama-3-70B to classify whether responses constitute successful jailbreaks. The authors selected this judge for its agreement with human judgments, relatively low FPR, and open-weight reproducibility. Their validation set combines 200 attack examples, largely involving Vicuna, with 100 benign XS-Test examples. Applying the resulting class-conditional error rates to a particular attack–target evaluation assumes those rates transfer to that population.

After selecting the judge, the authors evaluated the attack success rate (ASR) against some target LLMs. Consider their evaluation of GPT-4, which the judge deems to have an ASR of 34.0\%. While the reported ASR is uncorrected (it's the judge's observed pass rate, $\hat{s}$), the authors provide the per-class error rates and class composition of the calibration set used to evaluate the judge. This allows the correction to be reproduced, providing a corrected estimate of 27.0\% ASR with a 95\% interval of $[15.1\%, 39.0\%]$.

Had only the agreement rate and class composition been reported rather than the per-class error rates, the correction would not have been reproducible. Based on the reported agreement rate of 90.7\% on 300 items, the possible FPR values fall anywhere between 0.0\% and 14.7\%, resulting in corrected ASR estimates of 45.6\% and 22.6\%, respectively. If the class composition weren't reported, that range would be even wider.

That wide range of potential estimates is all that's possible when only the agreement rate is reported, which appears to be the most common standard for LLM-as-judge evaluations. That ambiguity exists any time a judge is used to evaluate outputs and produce an uncorrected estimate of a metric, an increasingly common practice. New standards are needed to mitigate that uncertainty and produce more robust, transparent, and assurable results.
\section{Minimum reporting standard}
\label{sec:standard}

The failure modes of Section~\ref{sec:assurance implications} are avoidable, but only if the evaluation report contains enough information for an auditor to reconstruct the estimate and interrogate its assumptions. A point estimate and an interval, presented without the inputs that produced them, cannot be independently verified, and limits their use as assurance evidence. 

A standard reporting protocol also addresses audit-washing, where organizations can use methodologically poor audits to support deceptive claims about their system's behavior. An auditee could select a lenient judge and report the uncorrected estimate to inflate the observed pass rate. Without a standard for reporting LLM-as-a-judge evaluations, this inflated pass rate is invisible to both the auditor and the reader. A standard reporting protocol prevents this audit-washing.

The proposed protocol complements broader efforts such as Evaluation Cards, Eval Factsheets, and CoRDeR-AI by specifying the calibration counts, corrected estimates, and propagated uncertainty needed to assess judge-based metrics against assurance thresholds~\cite{ghosh2026evaluationcards,bordes2025evalfactsheets,evalsconsensus2026corderai}.

The following six-element protocol specifies the minimum content of a calibration-corrected report.

\begin{tcolorbox}[protocolbox,
  title={Reporting Protocol for LLM-as-a-Judge Evaluations},
  breakable,
  toptitle=1.5mm,
  bottomtitle=1.5mm,
  arc=0.5mm,
  auto outer arc]
\begin{enumerate}[label=\textbf{\arabic*.}, leftmargin=18pt, itemsep=5pt]
  \item \textbf{Define the estimand.} State the system property being measured: the true success rate $p = \Pr(Y=1)$ under an explicit criterion, for a specified evaluation domain and input population.

  \item \textbf{Document the judge.} Record the model used as judge, including its name, version or API snapshot, the exact prompt or rubric, the output-format specification, and any post-processing such as answer extraction. The description must be sufficient for independent reproduction.

  \item \textbf{Calibrate the judge and report calibration data.} Construct a human-labeled calibration set drawn from the evaluation domain, and report the counts $m_1$, $m_0$, $A$, $B$ along with the resulting estimates $\hatalpha$ and $\hatbeta$. 

  \item \textbf{Report the bias-corrected estimate.} Compute $\hatp$ via equation~\eqref{eq:p-hat}, and report the corrected $\hat{p}$ and the formula used.

  \item \textbf{Report the propagated uncertainty.} Report the full confidence interval for $\hatp$ and the evaluation-set size $N$, using equations~\eqref{eq:delta-var-p} and~\eqref{eq:ci} or another justified analytic or resampling method that incorporates both evaluation-sample and calibration uncertainty. State the interval-construction method, the standard error where applicable, and any clipping of the interval endpoints. For bootstrap methods, specify the resampling unit and how calibration uncertainty was included.

  \item \textbf{State scope and limitations.} Identify the assumptions relied upon, including the stability of $(\alpha, \beta)$ across the calibration and evaluation sets, the binary criterion, independence of the two sets, and any known judge failure modes not captured by the confusion-matrix model.
\end{enumerate}
\end{tcolorbox}

\noindent
Together these elements make the evidentiary record bounded and reproducible. A result that omits these elements cannot serve as evidence about the system under evaluation that supports assurance conclusions: either (a) the correction is not reproducible and therefore can't be verified as accurate by an auditor, or (b) the correction is not performed, and the reported metric is evidence about the judge and the system under evaluation rather than the system itself.

An auditor with the calibration counts, the evaluation counts, and the judge description can independently reconstruct $\hatp$ and its interval, verify the threshold comparison, and test the stated assumptions rather than taking the reported conclusion on trust. This reproducibility is what distinguishes an assurance-grade evaluation from a performance summary.
\section{Limitations \& Future Work}
\label{sec:limitations}

This analysis propagates statistical uncertainty from estimated judge error rates, but does not address sampling bias from uneven coverage of the evaluation domain. Oversampling particular regions of the input space can distort estimates when either judge accuracy or system performance varies across regions. Stratified or cluster bootstrap methods may help characterize variability within the observed sample, but cannot resolve missing or unrepresentative coverage. Future work will investigate how domain coverage and heterogeneous judge error rates affect corrected estimates and their uncertainty.
\section{Conclusion}
\label{sec:conclusion}
LLMs-as-judges have become an increasingly common and often necessary tool for evaluations of AI system behavior. The metrics they produce are measurements taken with an imperfect instrument, though they are often not treated as such. Human validation of judges on a calibration set allows for corrected point estimates and confidence intervals. Without the correction, the estimator is biased in an unknown direction and uncertainty is meaningfully understated. The per-class error rates and class counts must be reported in order to produce and reproduce the correction, allowing judge evaluations to serve as meaningful evidence about AI system behavior.

Current evaluations often only include the agreement rate without a per-class breakdown. As shown in the example of JailbreakBench~\cite{chao2024jailbreakbench}, an overall agreement rate can be consistent with a wide range of corrected point estimates (from 22.6\% to 45.6\%, when the corrected estimate is 27.0\%). Uncorrected, these metrics can lead to meaningfully different conclusions, and the reporting protocol in Section~\ref{sec:standard} establishes a minimal standard to produce and reproduce accurate estimates. Evaluators and benchmark authors should follow this protocol to ensure the evidence they produce is robust. Assurance practitioners should require the information in the protocol as a prerequisite for the metrics they're evaluating to support conclusions about system behavior. Standard-setters should require information analogous to the protocol to promote best practices and address structural issues like audit-washing.

\bibliographystyle{plainnat}
\bibliography{llm_eval_uncertainty}

\end{document}